\documentclass[a4paper,twoside]{article}

\usepackage{epsfig}
\usepackage{subcaption}
\usepackage{calc}
\usepackage{amssymb}
\usepackage{amstext}
\usepackage{amsmath}
\usepackage{amsthm}
\usepackage{multicol}
\usepackage{pslatex}
\usepackage{apalike}
\usepackage{algorithm2e}
\usepackage[bottom]{footmisc}
\usepackage{graphicx}
\usepackage{xcolor}
\usepackage{mdframed}
\usepackage{caption}
\usepackage{microtype}
\usepackage{booktabs}
\usepackage{SCITEPRESS}     % Please add other packages that you may need BEFORE the SCITEPRESS.sty package.
\newtheorem{propriete}{\textbf{Property}}

\begin{document}

\title{A Formal Verification Approach for Mitigating Neural Network Approximations of ACAS-Xu}

\author{\authorname{Martin Boniol\sup{1,2}\orcidAuthor{0009-0005-0544-6778}, 
Julien Brunel\sup{2}\orcidAuthor{0009-0004-3639-6681}, 
Jean-Baptiste Chaudron\sup{1}\orcidAuthor{0000-0002-2142-1336},
Christophe Garion\sup{1}\orcidAuthor{0000-0002-4467-2939} and
Xavier Thirioux\sup{1}\orcidAuthor{0009-0002-1126-6835}}
\affiliation{\sup{1}ISAE-SUPAERO, Université de Toulouse, Toulouse, France}
\affiliation{\sup{2}ONERA, DTIS, Université de Toulouse, Toulouse, France}
\email{martin.boniol@isae-supaero.fr, jean-baptiste.chaudron@isae-supaero.fr, christophe.garion@isae-supaero.fr, xavier.thirioux@isae-supaero.fr, julien.brunel@onera.fr}
}


\abstract{
  Ensuring air traffic safety relies on highly sophisticated collision avoidance systems. 
  This work focuses on ACAS-Xu, a system designed for unmanned aircraft collision avoidance. 
  Its decision logic is implemented through Look-Up Tables (LUTs) generated from Markov Decision Processes (MDP), 
  whose large size poses challenges for UAV deployment. 
  Recent studies have proposed Neural Networks (NNs) as lightweight approximations of these tables, 
  yet understanding their limitations and unsafe behaviors remains an open problem. 
  In this work, we first provide a detailed analysis and clarification of ACAS-Xu’s operational behavior, 
  addressing ambiguities in existing literature. 
  Then, we introduce a framework for identifying and characterizing weaknesses in NN-based approximations of ACAS-Xu. 
  The method relies on a structured behavioral specification (covering nominal, single-intruder, 
  and multi-intruder scenarios) to detect regions where the NN deviate from the certified logic. 
  This analysis enables the systematic localization of unsafe regions and supports the construction of an efficient reduced Safety Net, 
  ensuring robust advisory generation even in complex encounter conditions.}

\onecolumn \maketitle \normalsize \setcounter{footnote}{0} \vfill

\emph{This is a preprint version and it has not undergone peer review or any post-submission improvements or corrections.
The Version of Record of this contribution is published in ICCAS 2026, and will be available online.}

\section{\uppercase{Introduction}}
\label{sec:introduction}

Ensuring flight safety in increasingly crowded airspaces requires sophisticated anti-collision systems.
As air traffic grows and operational contexts diversify, traditional Traffic Collision Avoidance System (TCAS) architectures have reached their practical limits \cite{Gotlieb2012TCAS,Tang2018TCASMultiAircraft}.
The Airborne Collision Avoidance System X (ACAS-X) was introduced as a next-generation framework employing advanced probabilistic modeling, 
and extends collision avoidance to General Aviation and Unmanned Aerial Vehicles (UAVs) through its variants ACAS-Xa and ACAS-Xu \cite{GuideAcas}.
This work focuses on ACAS-Xu, the variant designed for unmanned aircraft, which supports both horizontal and vertical avoidance strategies \cite{Mops}.
At its core, ACAS-Xu encodes its decision logic through Look-Up Tables (LUTs) storing precomputed optimal actions derived offline via Markov Decision Processes (MDP) 
\cite{Kochenderfer2011DP,Kochenderfer2012ACASX}, enabling rapid onboard decisions.
However, these LUTs require several gigabytes of memory, making deployment on resource-constrained UAVs challenging.
To address this, recent research has proposed replacing LUTs with Neural Networks (NNs) that approximate the ACAS-Xu decision logic 
\cite{SafetyNet,DnnCompression}, drastically reducing memory requirements while preserving real-time decision capability.

However, before such neural approximations can be confidently integrated into operational systems, 
it is essential to understand their limitations and failure modes rather than only verifying their correctness.
Indeed, previous studies \cite{Unsafe,ArthurPhd} have shown that the existing NNs used for ACAS-Xu compression can 
exhibit unsafe behaviors under certain encounter conditions. As we are dealing with approximation-based architectures, 
it is inherent that some cases will deviate from the reference truth tables (LUT).
In this context, our work proposes a systematic framework aimed at analyzing the weaknesses of NNs approximating the ACAS-Xu logic and identifying 
the regions where mitigation means should be applied. Building upon the hybrid certification approach of \cite{SafetyNet}, 
our framework extends the analysis to a broader behavioral level by relying on functional requirements derived from the ACAS-Xu LUT, 
expressed as domain-specific properties that also cover complex multi-intruder scenarios.
This property-driven assessment makes it possible to detect general weaknesses in the approximation and to refine the analysis over specific LUT regions where 
deviations occur. Furthermore, by leveraging efficient formal solvers, we ensure rigorous verification of these properties, 
providing both behavioral insight and formal assurance regarding the system’s performance under challenging encounter conditions. 

The paper is organized as follows.
Sections~\ref{sec:acasxu} and~\ref{sec:nn_architecture} introduce ACAS-Xu and its neural network approximations; 
Section~\ref{sec:analysis} presents our behavioral specification (Section~\ref{sec:spec}), verification results (Section~\ref{sec:verif-results}), 
and the resulting focused LUT analysis and Safety Net (Sections~\ref{sec:focused} and~\ref{sec:safetynet}); 
Section~\ref{sec:related_works} reviews related work; and Section~\ref{sec:conclusion} concludes.

\section{\uppercase{Overall operations of the ACAS-Xu}}
\label{sec:acasxu}

ACAS-Xu serves as a last-resort safety mechanism to prevent midair collisions. 
It operates autonomously and independently of both the aircraft’s navigation systems and any ground-based air traffic control services \cite{Mops}.
The system provides two types of alerts : 
Traffic Advisories (TAs), which assist pilots in visually identifying nearby aircraft and prepare them for potential resolution advisories. 
And Resolution Advisories (RAs), which provide pilots with recommended avoidance maneuvers. 
A RA indicates to tell the pilot the range of vertical or horizontal rates within which the aircraft should be flown to prevent a collision. 
When both aircraft are equipped with ACAS, the systems communicate to coordinate complementary resolution instructions.

\subsection{Horizontal Decision-Making in ACAS-X}

\begin{figure}[h]
    \centering
    \includegraphics[width=5cm]{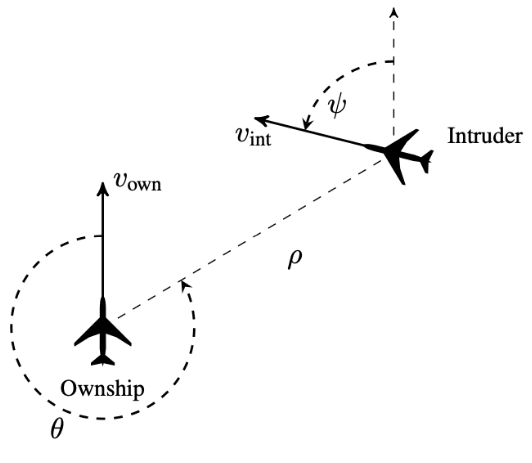}
    \caption{ACAS-Xu geometry \cite{Reluplex}}
    \label{param}
\end{figure}

In this work, we will focus exclusively on RA-type alerts and will consider only horizontal avoidance instructions. 
The selection of resolution maneuvers for vertical and horizontal avoidance is conducted independently. 
Horizontal decision-making is done using LUTs to choose which action to send to pilots, depending on the state of the problem, 
among the following: Clear of Conflict (COC), Weak Left (WL), Weak Right (WR), Strong Left (SL), Strong Right (SR).
The LUTs enumerate approximately 90 million encounter scenarios between two aircraft, each defined by flight parameters such as speed, 
distance, and relative heading (Figure~\ref{param}).
For each scenario, a cost is associated with each of the five possible actions; the advisory is selected as the action with the minimum cost.

\subsection{Multi-Intruders Avoidance Collision}

In some situations, an aircraft may face potential collisions with multiple intruders simultaneously. 
In such cases, the system must be able to determine the optimal maneuver to effectively avoid all threats. 

\begin{figure}[h]
    \hspace{-0.2cm}
    \includegraphics[width=7cm]{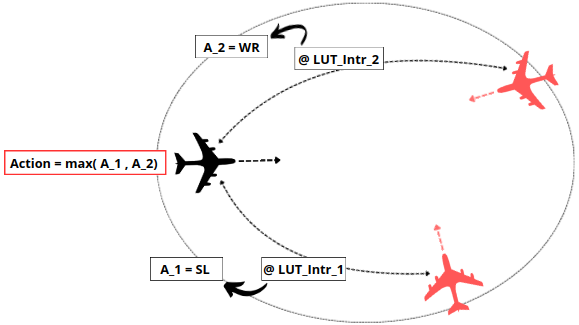}
    \caption{ACAS-Xu Multi-intruders example}
    \label{fig:multi}
\end{figure}

The decision-making process for multi-intruder scenarios follows the same principles as those used for single-intruder avoidance. 
The system evaluates potential actions independently for each intruder by computing an individual action selection based on the LUT.
To determine the final advisory action, the system compares the computed actions for each intruder and selects the one with the highest cost. 
This ensures that the maneuver chosen is the safest option, effectively mitigating the most critical collision risk while still accounting for all threats. 
An example of such situation is given in Figure \ref{fig:multi}.
This is an ad-hoc extension of the single-intruder logic, shown to be suboptimal compared to methods explicitly designed for multi-agent coordination, 
such as deep multi-agent reinforcement learning \cite{Roux2025}.

\section{\uppercase{ACAS-Xu compression}}
\label{sec:nn_architecture}

The five horizontal-avoidance LUTs used in ACAS-Xu (one per previous advisory) total approximately 5 GB, 
with vertical avoidance requiring additional storage, making deployment on resource-constrained UAVs a critical challenge.
To address this, the research community has proposed replacing LUT-based decision-making with NNs \cite{Reluplex}: 
networks trained on LUT data replicate ACAS-Xu behavior while drastically reducing storage requirements.
Several neural network architectures and training strategies have been proposed to replace LUT-based decision-making in ACAS-Xu, 
with the goal of preserving the same level of reliability and accuracy. However, these approximations are inherently imperfect, 
and ensuring safe behavior under all operational conditions remains a major challenge. The key objective is therefore to identify their weaknesses and unsafe regions, 
so as to guide the application of mitigation strategies that can enhance the overall robustness of the system.

\subsection{Compression into Neural Networks}

The first networks we consider are those developed in \cite{DnnCompression}. 
The objective was to use a deep neural network based approach to map input variables to collision avoidance advisories. 
Instead of searching large LUTs, the system assigns a score to each advisory, with the lowest score corresponding to the optimal avoidance action.
For the remaining of the paper, these networks are denoted by "\textbf{Julian\_networks}" (or \textbf{J\_nn}).
As with LUTs, the system determines its advisory based on sensor data, which provides a five-dimensional state vector as input of the network : 
(i) $\rho$: Distance between the ownship and the intruder; 
(ii) $\theta$: Angle to the intruder relative to the ownship’s heading direction; 
(iii) $\psi$: Intruder's heading angle relative to the ownship's heading;
(iv) $v_{own}$: Speed of the ownship;
(v) $v_{int}$: Speed of the intruder; 

Based on these inputs, the system outputs one of the five possible horizontal advisories: COC, WL, WR, SL, SR.
The advisory decision-making process is handled by an array of 45 Deep Neural Networks. 
These networks are created by discretizing two input parameters: $\tau$ (Time to loss of vertical separation) and $a_{prev}$ (Previous advisory).
This discretization results in 45 unique networks, each trained for a different scenario.
Each DNN configuration has : 5 inputs (the remaining state dimensions), 5 outputs (corresponding to the advisories) and 6 hidden layers with 50 nodes each. 
They are fully connected architectures using ReLU activation functions.
By leveraging this DNN-based structure, ACAS-Xu significantly reduces memory requirements while maintaining high-speed, 
real-time decision-making for collision avoidance in autonomous aircraft and drones.

\subsection{Alternative Neural Networks}

In addition to the Julian networks, 
we also consider two alternative sets sharing the same architecture but trained specifically for scenarios where 
the intruder is on the same horizontal plane as the ownship ($\tau = 0$), with different training strategies:
\begin{itemize}
    \item \textbf{Adversarial\_networks (Ad\_nn)} : A set of five trained, one for each LUT. 
    These networks were trained with the goal of satisfying a specific property we will introduce (cf. \cite{ArthurPhd}). 
    The learning strategy of these networks was focusing on training the models around the points of the LUTs.

    \item \textbf{Corners\_networks (Co\_nn)} : Another set of five trained networks, one for each LUT. 
    These networks were trained with the same objective of satisfying a specific property like the Adversarial networks. 
    But the learning strategy was different and was focusing on training the models specifically on the points of the LUTs.
    
\end{itemize}

\section{\uppercase{Analysis of unsafe regions of Neural Network}}
\label{sec:analysis}
To ensure reliable operations of the ACAS-Xu system when replacing LUTs with neural network approximations, 
it is essential to identify and analyze regions where network behavior may deviate from the expected safety logic. Our approach follows two steps:
first, a formal verification phase using a specification derived from the reference LUT detects critical or potentially unsafe input regions;
second, a focused analysis on the corresponding LUT points characterizes deviations and assesses their operational impact, 
guiding the application of appropriate mitigation strategies.

\subsection{Introducing a Specification for ACAS-Xu}
\label{sec:spec}

The first step toward identifying unsafe regions is the construction of a specification capturing the expected behavior of the ACAS-Xu system.
This specification combines domain-specific properties derived from the reference LUT with behavioral requirements reflecting how 
neural approximations should respond in equivalent operational conditions.
Rather than only verifying whether networks reproduce LUT outputs, it formalizes high-level behavioral expectations, 
checking that the system provides coherent advisories across representative encounter scenarios.
While some properties have been proposed in the literature via Reluplex-based verification \cite{Reluplex}, 
they often address isolated cases without structured organization, limiting behavioral coverage analysis.
To overcome this, we introduce a three-category classification of expected behaviors:
\begin{itemize}
    \item \textbf{Group A --- Nominal Scenarios:} Cases where no avoidance is required and the system should maintain a COC advisory.
    \item \textbf{Group B --- Single-Intruder Avoidance:} Scenarios where the system must provide a timely and appropriate avoidance maneuver.
    \item \textbf{Group C --- Multi-Intruder Conflicts:} Situations with multiple simultaneous threats requiring a coherent and safe resolution.
\end{itemize}

All properties are defined for the horizontal plane ($\tau = 0$), covering a broad range of flight scenarios involving two or more aircraft.
The specification comprises 11 properties in total: 3 in Group A (P1--P3), 5 in Group B (P4--P8), and 3 in Group C (P9--P11).
Properties~1, 3, 5, 6, 7 and~8 are adapted from \cite{Reluplex}; properties~2, 4, 9, 10 and~11 are original contributions of this work.
One representative example per group is given below to illustrate the structure of the specification.

\setcounter{propriete}{1}
\begin{propriete} %2
    If the intruder is approaching from behind at a lower speed, the network advises COC. \\
    Input constraints: $55000 \leq \rho \leq 10000$,
    $-3.1416 \leq \theta \leq -3.1416 + 0.01$,
    $-0.06 \leq \psi \leq 0.06$,
    $800 \leq v_{own} \leq 1200$,
    $0.0 \leq v_{int} \leq 300$ \\
    Desired output: COC
\end{propriete}

\setcounter{propriete}{6}
\begin{propriete} %7
    If the intruder is near and approaching from the left, the network advises SR. \\
    Input constraints: $250 \leq \rho \leq 400$,
    $0.2 \leq \theta \leq 0.4$,
    $-3.1416 \leq \psi \leq -3.1416 + 0.01$,
    $100 \leq v_{own} \leq 400$,
    $0.0 \leq v_{int} \leq 400$ \\
    Desired output: SR
\end{propriete}

\setcounter{propriete}{9}
\begin{propriete} %10
    If intruder~1 is directly ahead and moving toward, and intruder~2 is approaching from the left, the network advises a right turn (WR or SR). \\
    Intruder~1 Input constraints: $1500 \leq \rho_1 \leq 1800$, 
    $-0.06 \leq \theta_1 \leq 0.06$, 
    $\psi_1 \geq 3.10$, 
    $300 \leq v_{own-1} \leq 600$, 
    $300 \leq v_{int-1} \leq 600$ \\
    Intruder~2 Input constraints: $1500 \leq \rho_2 \leq 1800$, 
    $0.2 \leq \theta_2 \leq 0.4$, 
    $-3.141592 \leq \psi_2 \leq -3.141592 + 0.005$, 
    $300 \leq v_{own-2} \leq 600$, 
    $200 \leq v_{int-2} \leq 600$ \\
    Desired output: WR or SR
\end{propriete}

\begin{figure}[h]
    \centering
        \includegraphics[width=6cm]{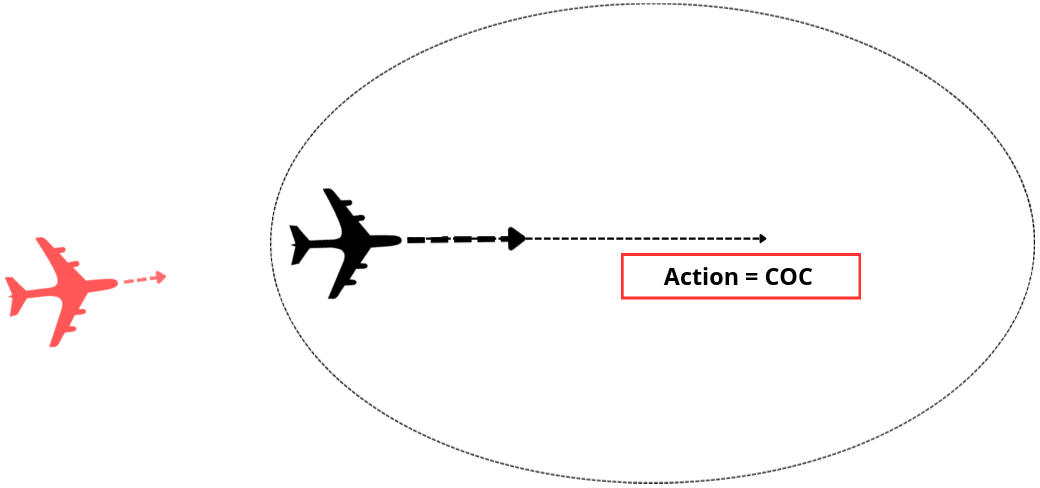}
        \caption{Group A scenario: intruder behind at lower speed, network advises COC.}
        \label{fig:group1}
\end{figure}

\begin{figure}[h]
    \centering
    \includegraphics[width=5cm]{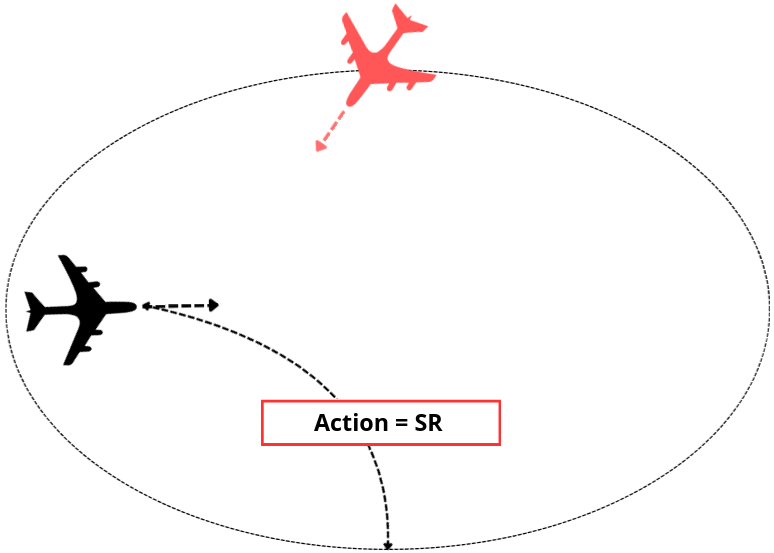}
    \caption{Group B scenario: intruder nearby from the left, network advises SR.}
    \label{fig:group2}
\end{figure}

\begin{figure}[h]
    \centering
    \includegraphics[width=5cm]{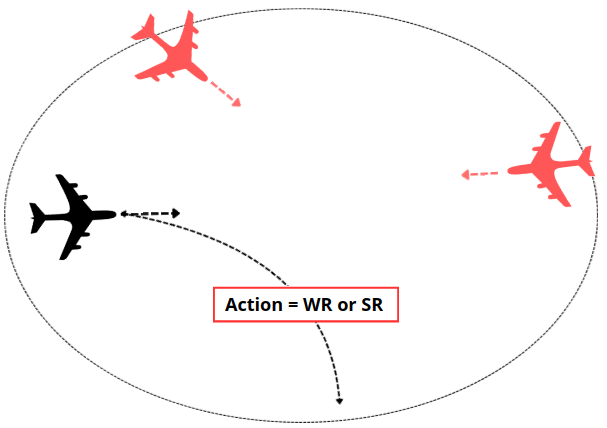}
    \caption{Group C scenario: two simultaneous threats, network advises WR or SR.}
    \label{fig:group3}
\end{figure}

The three groups are illustrated by representative scenarios in Figures~\ref{fig:group1}, \ref{fig:group2}, and \ref{fig:group3}, respectively.

\subsection{Verification Results}
\label{sec:verif-results}

To evaluate the reliability of the neural network-based ACAS-Xu system, we conducted a series of experiments using the previously defined domain-specific properties. 
These tests were performed on the different neural network architectures available, including: J\_nn \cite{DnnCompression}, Ad\_nn and Co\_nn. 
We use the CAISAR platform \cite{Caisar} to express our properties. This platform provides access to several solvers for formal verification. 
Among the ones available, we choose to use Marabou \cite{Marabou}. 
Marabou is a verification tool designed for analyzing NNs, particularly deep learning models used in safety-critical systems. 
It is an extension of Reluplex \cite{Reluplex}, optimized for efficiency and scalability when verifying properties of networks with ReLU activation functions.
Each property defines specific constraints on the flight state variables, such as distance or relative angle or speed, which describe particular encounter scenarios. 
These constraints are expressed as input intervals and 
are propagated through the NNs by Marabou to formally assess whether the network's output satisfies the expected advisory behavior 
(Interval Bound Propagation).
In addition to Marabou, we also employ the alpha-beta-CROWN ($\alpha$-$\beta$-CROWN) verifier \cite{beta-CROWN,alpha-CROWN,CROWN}, 
implemented through the AutoLiRPA framework \cite{Xu2020autoLiRPA}. 
$\alpha$-$\beta$-CROWN is a state-of-the-art neural network verification tool that combines linear relaxation-based bound propagation with 
branch-and-bound search to achieve both scalability and tightness of verification bounds. Unlike purely symbolic methods, 
it leverages efficient numerical optimization to reason about network behavior, making it particularly suitable for large and complex architectures.
By expressing and executing verification tasks through the CAISAR platform, we can efficiently apply $\alpha$-$\beta$-CROWN to our networks, 
complementing Marabou with a method capable of handling non-linear activations and providing sound certified bounds. Due to its efficiency, 
$\alpha$-$\beta$-CROWN also enables the verification of Multi-Intruder properties, which would be challenging to assess with other solvers. 
This integration strengthens our verification workflow, ensuring greater confidence in the safe and reliable operation of the ACAS-Xu system. 

In all cases, if the network fails to meet the property within the defined input constraints, Marabou or $\alpha$-$\beta$-CROWN generate a concrete counterexample: 
a specific input state for which the network produces an invalid advisory. These counterexamples represent valid and actionable test cases, 
which can be cross-checked against the original system to understand the nature of the violation. 
In parallel, the same verification process was applied to the original ACAS-Xu LUTs in order to ensure that the defined properties were fully consistent with 
the reference system’s behavior. For each property, all LUT entries whose input parameters satisfied the corresponding constraints were extracted, 
and the associated advisories were compared against the expected outcomes defined by the property. 
This exhaustive analysis confirmed that the specification accurately reflects the intended decision logic of ACAS-Xu, 
rather than introducing any external or artificial assumptions.
All properties were successfully validated on the LUTs, demonstrating that they are well-founded representations of the system’s true operational behavior. 
Consequently, any property violation detected in a neural network can be confidently interpreted as a genuine deviation from the certified ACAS-Xu logic. 
We present in Table~\ref{tab:resultats_properties} the results of the verification of each property from our specification on the three sets of NNs.
The verification was performed on a workstation equipped with an Intel Core i7 processor (5.2 GHz, 32 GB RAM). 
The average computation time ranged from 30 minutes to 1 hour for properties in Groups 1 and 2  on one neural network, 
while Group 3 required 2 to 3 hours per property on one neural network due to the increased complexity of 
the corresponding constraints.

\begin{table}[h]
    \centering
    \caption{Testing Domain-Specific Properties on Different Neural Networks}
    \label{tab:resultats_properties}
    \resizebox{0.8\columnwidth}{!}{
        \begin{tabular}{c c c c c}
            \toprule
            \textbf{P} & \textbf{J\_nn} & \textbf{Ad\_nn} & \textbf{Co\_nn} & \textbf{LUT} \\
            \midrule
            \multicolumn{5}{l}{\textit{Group A --- Nominal scenarios}} \\
            $\mathbf{P}_{\mathbf{1}}$ & \textcolor{green}{Valid} & \textcolor{green}{Valid} & \textcolor{green}{Valid} & \textcolor{green}{Valid}\\
            $\mathbf{P}_{\mathbf{2}}$ & \textcolor{green}{Valid} & \textcolor{green}{Valid} & \textcolor{green}{Valid} & \textcolor{green}{Valid}\\
            $\mathbf{P}_{\mathbf{3}}$ & \textcolor{green}{Valid} & \textcolor{green}{Valid} & \textcolor{green}{Valid} & \textcolor{green}{Valid}\\
            \midrule
            \multicolumn{5}{l}{\textit{Group B --- Single-intruder avoidance}} \\
            $\mathbf{P}_{\mathbf{4}}$ & \textcolor{green}{Valid} & \textcolor{green}{Valid} & \textcolor{green}{Valid} & \textcolor{green}{Valid}\\
            $\mathbf{P}_{\mathbf{5}}$ & \textcolor{orange}{Invalid*} & \textcolor{red}{Invalid} & \textcolor{red}{Invalid} & \textcolor{green}{Valid}\\
            $\mathbf{P}_{\mathbf{6}}$ & \textcolor{orange}{Invalid*} & \textcolor{orange}{Invalid*} & \textcolor{orange}{Invalid*} & \textcolor{green}{Valid}\\
            $\mathbf{P}_{\mathbf{7}}$ & \textcolor{red}{Invalid} & \textcolor{green}{Valid} & \textcolor{red}{Invalid} & \textcolor{green}{Valid}\\
            $\mathbf{P}_{\mathbf{8}}$ & \textcolor{orange}{Invalid*} & \textcolor{red}{Invalid} & \textcolor{green}{Valid} & \textcolor{green}{Valid}\\
            \midrule
            \multicolumn{5}{l}{\textit{Group C --- Multi-intruder conflicts}} \\
            $\mathbf{P}_{\mathbf{9}}$ & \textcolor{red}{Invalid} & - & - & \textcolor{green}{Valid}\\
            $\mathbf{P}_{\mathbf{10}}$ & \textcolor{red}{Invalid} & - & - & \textcolor{green}{Valid}\\
            $\mathbf{P}_{\mathbf{11}}$ & \textcolor{red}{Invalid} & - & - & \textcolor{green}{Valid}\\
            \bottomrule
        \end{tabular}
    }
\end{table}

\textcolor{orange}{Invalid*}: property violated by at least one of the 5 networks in the set (one network per LUT, i.e., per $a_{prev}$ value), but not all five. 
``-'': not applicable, as Ad\_nn and Co\_nn are pure classifiers (outputting a discrete advisory) and cannot reason over score aggregation required for multi-intruder properties.

All properties from Group 1 (Properties 1-3) were successfully validated, 
confirming that the networks consistently provide a COC advisory when required, in single intruder scenarios. 
In contrast, all networks encounter difficulties with the Group 2 properties (Properties 4-8), 
which correspond to situations where the system must select a specific avoidance maneuver rather than maintaining a COC state. 
These scenarios are inherently more demanding, as they require a precise and consistent decision under asymmetric or time-critical conditions. 
The observed inconsistencies reveal specific regions of weakness, 
typically grouping the LUT points for which the minimum action associated is a specific avoidance advisory other than COC. 

The challenge becomes even more significant when dealing with multiple simultaneous threats. 
Only the J\_nn network was evaluated on the Group 3 properties (Properties 9–11), 
since the other two network sets (Ad\_nn and Co\_nn) were trained for classification tasks, i.e. 
to output the most likely advisory without considering the associated score. 
In contrast, the Julian network was trained following the score of each possible action, theoretically enabling it to reason over multiple threats. 
Nevertheless, it still failed to satisfy any of the multi-intruder properties.
A particularly insightful observation arises from these tests: the multi-intruder scenarios include configurations that, when considered individually, 
correspond to validated LUT points. In other words, the networks behave correctly for each intruder taken separately, yet fail when both are active simultaneously. 
This demonstrates that current approximations are unable to capture the interaction dynamics between multiple threats.
A limitation that cannot be corrected simply by applying a safety net, as it is proposed in \cite{SafetyNet}, 
since the error lies in the network’s decision structure itself rather than in localized approximation gaps. 
Within the proposed framework, these results provide valuable information for detecting and localizing unsafe regions. 
By combining property-based verification with behavioral classification, 
we can identify the conditions under which the networks deviate from the certified logic and understand the nature of those deviations,
whether they stem from unstable decision boundaries, conflicting score evaluations, or an inability to integrate multiple threat assessments. 
Consequently, this approach enables a targeted definition of mitigation zones. 
Indeed, the main weakness identified across the three network sets corresponds to scenarios requiring a specific avoidance maneuver, 
such as advising a left or right turn. The detection of these unsafe regions remains, however, an approximate localization, 
as the current analysis does not yet quantify the proportion of correct versus incorrect advisories within each region. 
To achieve a more precise understanding of the system’s behavior, 
a focused analysis must therefore be performed on the LUT points corresponding to these critical areas.

\subsection{Focused Analysis on the LUT Points}
\label{sec:focused}

A more detailed analysis was conducted on the LUT points corresponding to the scenarios covered by Group 2 of our specification (Properties 4–8), 
which represent situations where the system must issue a specific avoidance maneuver. 
It is important to highlight that over 90\% of the flight states enumerated in the ACAS-Xu LUTs result in a COC advisory. 
These are typically the states we do not want to consider. According to our results, from Table \ref{tab:resultats_properties}, 
these flight states are well manage by the NNs (see the results on Properties 1 to 3).  
To better localize and characterize the unsafe regions, we restricted our analysis to the subset of LUT entries that do not produce a COC advisory. 
This subset encompasses the most safety-critical and decision-sensitive situations, where the system must choose and maintain the appropriate avoidance maneuver, 
precisely the conditions under which the networks have shown the greatest variability and inconsistency. 

\begin{table}[h!]
    \centering
    \caption{Network Conformity on Non-COC LUT Points}
    \label{tab:resultats_tests}
    \resizebox{0.8\columnwidth}{!}{
        \begin{tabular}{c c c c}
            \toprule
            \textbf{LUT} & \textbf{J\_nn} & \textbf{Ad\_nn} & \textbf{Co\_nn} \\
            \midrule
            a\_prev = COC & 57.44\% & 50.79\% & 84.79\% \\
            a\_prev = WL & 68.53\% & 56.36\% & 87.74\% \\
            a\_prev = WR & 69.95\% & 55.58\% & 82.85\% \\
            a\_prev = SL & 59.87\% & 53.66\% & 87.23\% \\
            a\_prev = SR & 59.58\% & 51.61\% & 88.70\% \\
            \bottomrule
        \end{tabular}
    }
\end{table}

The results of this focused analysis are presented in Table~\ref{tab:resultats_tests}. 
A significant discrepancy in accuracy can be observed between the networks and the reference LUT. 
These findings are consistent with the trends highlighted in the previous subsection and in Table~\ref{tab:resultats_properties}.
Yet, it is worth noting that the accuracy values reported in Table~\ref{tab:resultats_tests} correspond to only about 10\% of the LUT, 
since the vast majority of entries lead to a COC advisory and were excluded from this analysis. When these results are scaled to the entire LUT, 
the overall accuracy levels are consistent with the global conformity rates of approximately 96–98\% observed in \cite{ArthurPhd}. 
Beyond confirming the existence of unsafe regions, this analysis provides a more detailed quantification of the LUT points associated with incorrect advisories, 
thereby allowing the precise identification of the zones where mitigation means should be applied. 

\subsection{Towards a Safety Net}
\label{sec:safetynet}

By applying the previous analysis approach, we are able to construct a reduced LUT composed only of the reference entries where 
the NNs fail to produce the correct advisory. During system execution, and particularly in avoidance situations, 
the current flight state can be checked against this reduced LUT: if it matches one of the identified critical states, 
the system retrieves the advisory directly from this LUT; otherwise, the neural network output is used. 
This reduced and safety-focused LUT thus acts as a Safety Net for the ACAS-Xu system.
Building such a Safety Net was the main objective of \cite{SafetyNet}. However, 
our contribution provides an efficient and systematic method for identifying the precise points that must be included within it. 
Through the strategy presented in Section~\ref{sec:analysis}, we focus exclusively on the most relevant subset of the LUT, the non-COC cases, 
while safely excluding nominal scenarios already validated in earlier stages. 
This selective exploration significantly reduces the verification effort while concentrating on the most safety-critical regions of the decision space. 
Unfortunately, as discussed in Subsection~\ref{sec:verif-results}, this Safety Net strategy alone is insufficient to handle multi-intruder scenarios. 
Additional or complementary mitigation techniques must therefore be investigated to ensure safe and consistent behavior under such complex conditions.

\section{\uppercase{Related works}}
\label{sec:related_works}

Several recent studies have addressed the formal verification of NNs in safety-critical systems such as ACAS-Xu. 
\cite{Reluplex} introduced Reluplex, one of the first SMT-based solvers for deep neural networks, proving advisory consistency for ACAS-Xu; however, 
its properties are not structured by operational scenario and its framework is restricted to single-intruder settings. 
\cite{ArthurPhd} formalized functional equivalence between the neural controller and the reference LUT, verifiable via SMT or MILP solvers, 
but focuses on point-wise equivalence without accounting for operational context. 
\cite{SafetyNet} introduced a certifiable hybrid architecture combining NN-based generation with a Safety Net reverting to LUT decisions in unverified regions, 
achieving a memory reduction from 4~GB to a few MB while aligning with EUROCAE WG-114 \cite{eurocaeWG114}; our framework builds on this hybrid approach 
with a more systematic, operationally grounded method for identifying the LUT entries the Safety Net must cover. 
Beyond such open-loop approaches, closed-loop analyses evaluate neural controllers jointly with aircraft dynamics: star set reachability methods 
\cite{Lopez2021StarSet,Sheikhi2023ClosedLoop} compute over-approximations of reachable states but remain computationally demanding, while \cite{Unsafe} 
combined state quantization with backreachability analysis to show that early ACAS-Xu compressions can be unsafe even under ideal assumptions. 
In contrast, our work shifts focus from proving absolute safety to systematically detecting and characterizing weakness regions, enabling targeted 
mitigation across a wide range of operational contexts, including multi-intruder encounters.

\section{\uppercase{Conclusion and discussion}}
\label{sec:conclusion}

This work introduced a framework for identifying weaknesses in neural network approximations of the ACAS-Xu collision avoidance system. 
Rather than focusing solely on formal verification, the proposed approach combines property-based behavioral analysis with targeted exploration of the LUT, 
allowing a systematic localization of unsafe regions where the networks fail to reproduce the certified decision logic. 
By defining a structured specification composed of domain-specific properties (covering nominal, single-intruder, 
and multi-intruder scenarios) we demonstrated how the approach can reveal the conditions under which the networks deviate from the reference behavior. 
Our focused analysis on the non-COC LUT points provided a detailed quantification of these deviations and guided the construction of an efficient reduced LUT, 
forming the basis of a Safety Net that can be used to ensure safe advisories during runtime. 
However, this mitigation strategy remains insufficient for multi-intruder situations, 
where network limitations stem from the underlying decision representation rather than local approximation errors. 
A key challenge in addressing multi-intruder situations lies in the representation and stability of action scores. 
To correctly reason over multiple threats, the system must retain the numerical scores associated with each advisory, 
rather than directly outputting a discrete class. This scoring approach allows the selection of the globally optimal action, 
but it also makes the model highly sensitive to small variations in network outputs. 
Even a minor numerical deviation between predicted scores can lead to an incorrect ranking and, consequently, an invalid advisory. 
Therefore, extending neural approximations to multi-intruder encounters requires not only architectural robustness but also improved control of score consistency and 
numerical precision.
Our structured analysis therefore provides deeper insight into the limitations of NN-based approximations and highlights areas where new mitigation strategies and 
architectures capable of handling complex multi-threat interactions are required. 
While the proposed specification provides a solid foundation for behavioral analysis, 
its current scope does not guarantee complete coverage of the ACAS-Xu operational domain. 
The defined properties focus primarily on representative and safety-critical scenarios, but they may not encompass all possible configurations within the LUT. 
As a result, some regions of the decision space could remain unexplored, potentially hiding subtle weaknesses of the neural approximations.
To address this limitation, the specification could be expanded to include a broader range of flight scenarios,
particularly those involving more complex or coordinated behaviors between aircraft. Introducing cooperative flights properties, for instance, 
would enable the evaluation of how multiple ACAS-Xu systems interact and respond jointly to conflict situations. 
Such extensions would not only improve the completeness of the verification process but also strengthen the detection of potential weaknesses in more realistic and 
dynamically coupled operational environments.
Overall, the proposed framework offers a practical and extensible methodology for analyzing, understanding, 
and improving neural approximations in safety-critical systems. 
This methodology could be replicated for any system featuring look-up tables approximated by NNs.

\bibliographystyle{apalike}
{\small
\bibliography{biblio}}

\end{document}